\documentclass[10pt,conference]{IEEEtran}
\IEEEoverridecommandlockouts
\usepackage{cite}
\usepackage{amsmath,amssymb,amsfonts}
\usepackage{algorithmic}
\usepackage{graphicx}
\usepackage{textcomp}
\usepackage{xcolor}
\usepackage{booktabs}
\usepackage{tabularx}
\usepackage{array}
 \usepackage{hyperref}
\def\BibTeX{{\rm B\kern-.05em{\sc i\kern-.025em b}\kern-.08em
    T\kern-.1667em\lower.7ex\hbox{E}\kern-.125emX}}
\begin{document}

\title{Horizon-Adaptive Residual Learning for Multi-Horizon Phycocyanin Forecasting}


\author{
\IEEEauthorblockN{Md Abu Taher\IEEEauthorrefmark{1}, Md Nazmul Kabir Sikder\IEEEauthorrefmark{2}, and Farah Ferdaus\IEEEauthorrefmark{1}}
\IEEEauthorblockA{\IEEEauthorrefmark{1}Lamar University, Beaumont, TX, USA\\
\IEEEauthorrefmark{2}Old Dominion University, Norfolk, VA, USA\\
\IEEEauthorrefmark{1}\{mtaher1, fferdaus\}@lamar.edu, \IEEEauthorrefmark{2}msikder@odu.edu}
}

\maketitle

\begin{abstract}

Phycocyanin fluorescence serves as a continuous indicator of cyanobacterial biomass, with multi-horizon forecasting aiding early bloom detection and water treatment planning. Long-term prediction presents challenges due to diminishing dependence between current and future states as lead time increases. This study redefines multi-horizon phycocyanin forecasting as a residual estimation problem: each model predicts the deviation of the future value from the most recent observation, inherently maintaining persistence. We evaluate direct and residual variants of Random Forest, XGBoost, and LightGBM models; introduce the Horizon Conditioned Residual (HCR)-LightGBM, which shares residual structure across different lead times by incorporating lead time as an input; and propose the Horizon Adaptive Residual Persistence (HARP) Ensemble, combining persistence, seasonal climatology, and HCR-LightGBM using non-negative weights optimized on validation data. Experiments utilize 15-minute interval records from two USGS stations near Houston, Texas, at six forecast horizons ranging from 12 hours to 10 days. Relative to the best-performing direct models, residual and hybrid methods decrease the mean root-mean-square error (RMSE) by 19.57\% at Station A and 27.03\% at Station B. Additionally, they maintain positive $R^2$ values at longer horizons where direct models often exhibit negative values. The best forecasting method remains station- and horizon-dependent.
\end{abstract}

\begin{IEEEkeywords}
Phycocyanin, cyanobacterial bloom early warning, long-horizon forecasting, residual learning, forecast skill, gradient-boosted trees
\end{IEEEkeywords}

\section{Introduction}

Cyanobacterial blooms degrade water quality, produce taste-and-odour compounds and toxins, increase treatment costs, and threaten ecological and public health~\cite{kutser2009cyanobacteria}. Phycocyanin is an optical indicator associated with cyanobacterial biomass; forecasting its relative fluorescence can therefore provide useful lead time for monitoring and treatment preparation. Operational decisions require more than one horizon: short-range forecasts support rapid alerts, while longer-range forecasts support planning.

The forecast horizon changes both the operational value of a prediction and the statistical difficulty of producing it. A 12-hour forecast can inform near-term monitoring, 1--2-day forecasts can support daily readiness, and 5--10-day forecasts can support longer-range planning. Evaluating only one lead time can therefore hide the point at which a method stops adding useful information. This study focuses on the entire horizon profile, rather than a single test error, as the primary evaluation criterion.

Multi-step forecasting becomes harder as the lead time grows because the relationship between the current state and the future target weakens. Recursive strategies may accumulate prediction errors, whereas direct strategies avoid feedback but fit each horizon separately and cannot share structure across lead times~\cite{taieb2012review}. This is especially relevant for high-frequency phycocyanin records, which combine persistent short-term behavior with seasonal and event-driven variation.

For a direct model trained under squared-error loss, weakening predictive information can pull forecasts toward the training distribution. Out-of-sample $R^2$ can then become negative, indicating performance below the test-set mean. The central empirical question is whether retaining the current observation through a residual formulation delays or avoids this loss of skill while still allowing nonlinear corrections.

Existing water-quality studies show that tree ensembles can represent nonlinear relationships among environmental variables~\cite{he2024recent,kim2023machine,kheimi2024phycocyanin}. However, many studies consider one horizon, regress the absolute future value, or report error without comparison to persistence and seasonal climatology. These choices make it difficult to determine whether a fitted model adds forecast skill as the horizon increases.

We address this gap by changing the learning target. Residual Random Forest (RF), Residual XGBoost, and Residual LightGBM predict the signed departure of the future phycocyanin value from the latest observation. HCR-LightGBM fits one residual model across all lead times using the horizon as an explicit input. HARP-Ensemble then combines persistence, seasonal climatology, and HCR-LightGBM with non-negative weights estimated on validation data. We evaluate these methods using 15-minute records from two USGS stations at 12-hour, 1-, 2-, 5-, 7-, and 10-day horizons. Forecast quality is reported with RMSE and $R^2$ score, the two metrics for which complete cross-horizon results are available.

The remainder of the paper is organised as follows. Section~II reviews data-driven water-quality forecasting, multi-step forecasting strategies, and reference-forecast evaluation, and states the gap this work fills. Section~III describes the study sites, data preparation, and evaluation protocol. Section~IV specifies the forecasting methods. Section~V reports results at both stations, Section~VI discusses their implications and limitations, and Section~VII concludes the paper.

\section{Literature Review and Contribution}

\textbf{Data-driven water-quality forecasting.} Machine-learning (ML) methods are increasingly used for surface-water-quality prediction because they can represent nonlinear, multivariate relationships without requiring a fully specified process model~\cite{he2024recent}. Kim \emph{et al.}~\cite{kim2023machine} used environmental variables to predict cyanobacterial alert levels and showed that class imbalance and resampling materially affect performance. Kheimi \emph{et al.}~\cite{kheimi2024phycocyanin} applied several tree-based methods directly to phycocyanin prediction using co-located water-quality variables. These studies establish that environmental sensor channels contain predictive information, but their principal objectives are classification, nowcasting, or single-horizon prediction. They do not show how accuracy changes over a common sequence of lead times. Fournier \emph{et al.}~\cite{fournier2024lstm} forecasted four-day maximum phycocyanin concentrations (µg/L) from depth-resolved monitoring observations, focusing on peak conditions rather than values aggregated over longer temporal intervals. By contrast, this work predicts phycocyanin relative fluorescence (RFU) at individual 15-minute intervals, thereby preserving short-term variability across forecast horizons ranging from 12 hours to 10 days.


\textbf{Tree-ensemble methods.} Random Forest reduces variance by averaging trees fitted to bootstrap samples and random feature subsets~\cite{breiman2001random}. XGBoost fits regularized trees sequentially~\cite{chen2016xgboost}, while LightGBM uses histogram-based split finding and leaf-wise growth for efficient training~\cite{ke2017lightgbm}. We hold these base learners fixed so that direct and residual formulations differ only in their target.

\textbf{Reference forecasts and skill.} Forecast error should be interpreted relative to a reference~\cite{wilks2011statistical}. Persistence carries the latest observation forward and is a strong short-horizon reference for autocorrelated records~\cite{hyndman2021forecasting}. Seasonal climatology returns the historical median for matching seasonal and diurnal conditions. Both are retained as reference formulations and as HARP-Ensemble components.

\textbf{Multi-step and residual forecasting.} Direct forecasting avoids recursive error accumulation but normally fits each horizon independently~\cite{taieb2012review}. Predicting the change from the current state instead of the absolute future value retains persistence as the default forecast and leaves only the deviation to be learned. HCR-LightGBM adds the horizon as input, enabling one residual model to share information across lead times.

\textbf{Gap.} Prior phycocyanin studies do not systematically connect residual learning, cross-horizon conditioning, and skill against persistence and climatology over operationally relevant lead times. The main contributions of this paper are:

\begin{itemize}
    \item A residual formulation that retains persistence and estimates only the horizon-dependent departure from it.
    \item HCR-LightGBM for cross-horizon residual learning and HARP-Ensemble for validation-weighted combination of reference and learned forecasts.
    \item Evaluation at six horizons and two USGS stations, demonstrating station- and horizon-dependent gains over direct tree ensembles. Table~\ref{tab:models_used} summarizes the evaluated reference, direct, residual, and proposed methods.
\end{itemize}


\section{Methodology}

\subsection{Study area and water quality data}

The water-quality data for Station A were collected from USGS monitoring station 294643095035200 \cite{usgs_station_a}. This station is located at Lynchburg Reservoir near CWA Canal Inflow, Baytown, Texas, USA. The site is in the coastal region of southeastern Texas and is influenced by reservoir conditions, canal inflow, and surrounding urban and industrial activities.

\begin{table}[htbp]
\centering
\caption{Forecasting methods evaluated in this study} 
\label{tab:models_used}
\setlength{\tabcolsep}{1pt}
\renewcommand{\arraystretch}{1}
\fontsize{7.85}{9.6}\selectfont
\begin{tabularx}{\columnwidth}{@{}>{\raggedright\arraybackslash}p{0.30\columnwidth}X@{}}
\toprule
\textbf{Method class} & \textbf{Methods used} \\
\midrule
Reference forecasts & Persistence, Seasonal Climatology \\
Direct tree ensembles & RF, XGBoost, LightGBM \\
Residual tree ensembles & Residual RF, Residual XGBoost, Residual LightGBM \\
Proposed component & HCR-LightGBM \\
Proposed method & HARP-Ensemble  \\
\bottomrule
\end{tabularx}
\end{table}

The water-quality data for Station B were collected from USGS monitoring station 295826095082200 \cite{usgs_station_b}. This station is located at the Lake Houston S Union Pacific RR Bridge near Houston, Texas, USA. The monitoring site is in southeastern Texas and is influenced by Lake Houston hydrodynamics, river inflow, bridge-adjacent flow conditions, and surrounding urban watershed activities.

For both stations, the monitored variables include temperature, specific conductance, dissolved oxygen, pH, chlorophyll, phycocyanin, and turbidity. In this study, phycocyanin relative fluorescence was used as the target variable for multi-horizon forecasting, while the remaining water-quality parameters were considered as input variables. Identical input features and chronological data partitions were used for both the direct and residual models to ensure a fair comparison.

\begin{figure}[!t]
\centering
\includegraphics[trim=0.3cm 0.2cm 0.25cm 0.2cm, clip, width = 0.99\columnwidth]{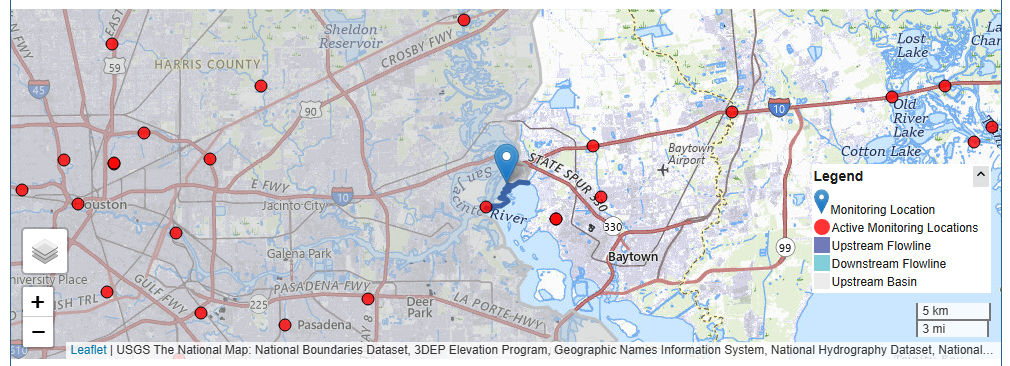}
\caption{Location of the study site, USGS monitoring station 294643095035200 (Lynchburg Reservoir near CWA Canal Inflow near Baytown, Texas, USA), and surrounding monitoring locations.}
\label{fig:study_site_map}
\end{figure}
\begin{figure}[!t]
    \centering
    \includegraphics[trim=0.2cm 0.3cm 0.2cm 0.2cm, clip, width = 0.99\linewidth]{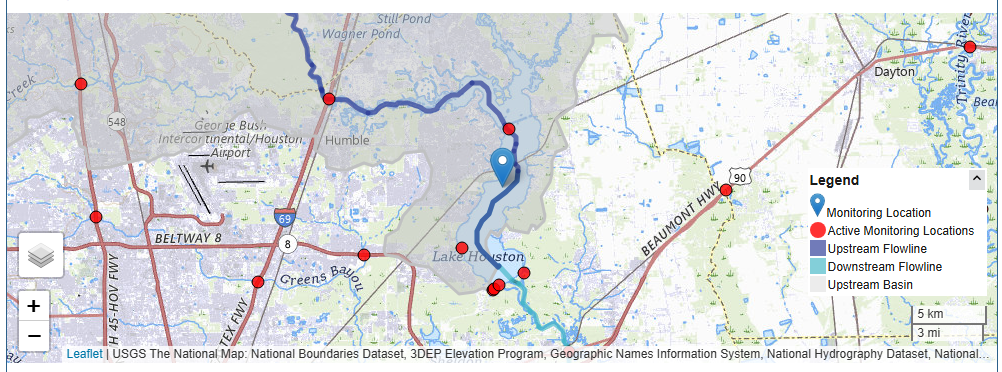}
    \caption{Location of the study site, USGS monitoring station 295826095082200 (Lk Houston S Union Pacific RR Bridge nr Houston, Texas, USA), and surrounding monitoring locations.}
    \label{fig:station_location}
\end{figure}

The sites represent distinct hydrodynamic settings: Station A is a reservoir site influenced by canal inflow, whereas Station B is on Lake Houston and influenced by river inflow. Their distinct temporal behaviors enable the evaluation of station-specific forecasting performance; however, because the models are trained independently, they do not demonstrate cross-station transferability.
Tables~\ref{tab:study_site} and~\ref{tab:study_site_b} summarize the datasets, and Figs.~\ref{fig:study_site_map} and~\ref{fig:station_location} show the monitoring locations.

\begin{table}[!t]
\centering
\caption{Station A dataset}
\label{tab:study_site}
\setlength{\tabcolsep}{3pt}
\renewcommand{\arraystretch}{1.05}
\begin{tabularx}{\columnwidth}{@{}>{\raggedright\arraybackslash}p{0.31\columnwidth}X@{}}
\toprule
\textbf{Item} & \textbf{Description} \\
\midrule
Data source & United States Geological Survey (USGS) \\
Station ID & 294643095035200 \\
Station name & Lynchburg Reservoir, CWA Canal Inflow, Baytown \\
Location & Near Baytown, Texas, USA \\
Approx. coordinates & 29$^\circ$46$'$43$''$N, 95$^\circ$03$'$52$''$W \\
Timeframe & 31 Oct, 2022 to 07 May, 2026 \\
Temporal resolution & 15 minutes \\
Input variables & Temperature, conductance, dissolved oxygen, pH, chlorophyll, phycocyanin, and turbidity \\
Target variable & Phycocyanin relative fluorescence (RFU)\\
\bottomrule
\end{tabularx}
\end{table}

\begin{table}[!t]
\centering
\caption{Station B dataset}
\label{tab:study_site_b}
\setlength{\tabcolsep}{3pt}
\renewcommand{\arraystretch}{1.05}
\begin{tabularx}{\columnwidth}{@{}>{\raggedright\arraybackslash}p{0.31\columnwidth}X@{}}
\toprule
\textbf{Item} & \textbf{Description} \\
\midrule
Data source & United States Geological Survey (USGS) \\
Station ID & 295826095082200 \\
Station name & Lake Houston S Union Pacific RR Bridge, Houston \\
Location & Near Houston, Texas, USA \\
Approx.coordinates & 29$^\circ$58$'$26$''$N, 95$^\circ$08$'$22$''$W \\
Timeframe & 21 Dec, 2022 to 31 Dec, 2025 \\
Temporal resolution & 15 minutes \\
Input variables & Temperature, conductance, dissolved oxygen, pH, chlorophyll, phycocyanin, and turbidity \\
Target variable & Phycocyanin relative fluorescence (RFU) \\
\bottomrule
\end{tabularx}
\end{table}

\subsection{Data processing}

Before model development, high-frequency water-quality records were sorted chronologically and resampled at a uniform 15-minute interval. Missing phycocyanin observations represented 2.20\% and 11.85\% of the resampled records at Stations A and B, respectively. The longest consecutive gaps in the original phycocyanin records were 1,941 and 2,619 15-minute intervals (20.22 and 27.28 days) at Stations A and B, respectively.
Data gaps were handled using time-based linear interpolation for short gaps, while records with remaining incomplete data were excluded. The refined dataset was then reformatted into supervised learning samples by pairing historical multivariate water-quality observations with future phycocyanin targets at multiple forecast horizons. Every method used the same samples, so error differences reflect the method, not data preparation.

At a 15-minute sampling interval, the six horizons correspond to 48, 96, 192, 480, 672, and 960 time steps. For each issue time $t$, predictors contain information available at $t$, and the target is aligned to $y_{t+h}$. Samples without a complete target at the requested horizon were excluded. Horizon alignment was performed before model fitting and was kept identical for direct and residual formulations.

The selected horizons cover short-range alerts (12 hours), daily readiness (1--2 days), medium-range planning (5--7 days), and an extended 10-day outlook. They also allow performance degradation to be examined as lead time increases.

\subsection{Hyperparameter Settings}

To ensure reproducibility, fixed hyperparameter settings were used for all method comparisons. The same hyperparameter configuration was applied to both direct and residual versions of each method, so that any difference between them reflects the change of learning target alone. Table~\ref{tab:hyperparameters} provides an overview of the hyperparameter settings used in this work. 


\begin{table}[!t]
\centering
\caption{Hyperparameter settings used in this study.}
\label{tab:hyperparameters}
\scriptsize
\resizebox{\columnwidth}{!}{%
\begin{tabular}{lll}
\hline
\textbf{Model} & \textbf{Hyperparameter} & \textbf{Value} \\
\hline
Random Forest & Number of trees & 300 \\
Random Forest & Maximum tree depth & 20 \\
Random Forest & Minimum samples for split & 5 \\
Random Forest & Minimum samples per leaf & 2 \\
Random Forest & Maximum features & Square root \\
\hline
XGBoost & Number of estimators & 500 \\
XGBoost & Maximum tree depth & 5 \\
XGBoost & Learning rate & 0.03 \\
XGBoost & Subsample ratio & 0.8 \\
XGBoost & Column-sample ratio & 0.8 \\
XGBoost & Objective function & Squared-error regression \\
\hline
LightGBM & Number of estimators & 500 \\
LightGBM & Learning rate & 0.03 \\
LightGBM & Number of leaves & 31 \\
LightGBM & Maximum tree depth & Unrestricted \\
LightGBM & Subsample ratio & 0.8 \\
LightGBM & Column-sample ratio & 0.8 \\
\hline
HCR-LightGBM & Number of estimators & 700 \\
HCR-LightGBM & Learning rate & 0.02 \\
HCR-LightGBM & Number of leaves & 31 \\
HCR-LightGBM & Maximum tree depth & Unrestricted \\
HCR-LightGBM & Subsample ratio & 0.8 \\
HCR-LightGBM & Column-sample ratio & 0.8 \\
HCR-LightGBM & L1 regularization & 0.05 \\
HCR-LightGBM & L2 regularization & 2.0 \\
\hline
HARP-Ensemble & Weight optimizer & Ridge regression \\
HARP-Ensemble & Ridge regularization $\alpha$ & 1.0 \\
HARP-Ensemble & Weight constraint & Non-negative coefficients \\
\hline
All models & Random seed & 42 \\
\hline
\end{tabular}%
}
\end{table}

\begin{figure}[!t]
    \centering
    \includegraphics[trim=0cm 9cm 10cm 0cm, clip, width=0.45\textwidth]{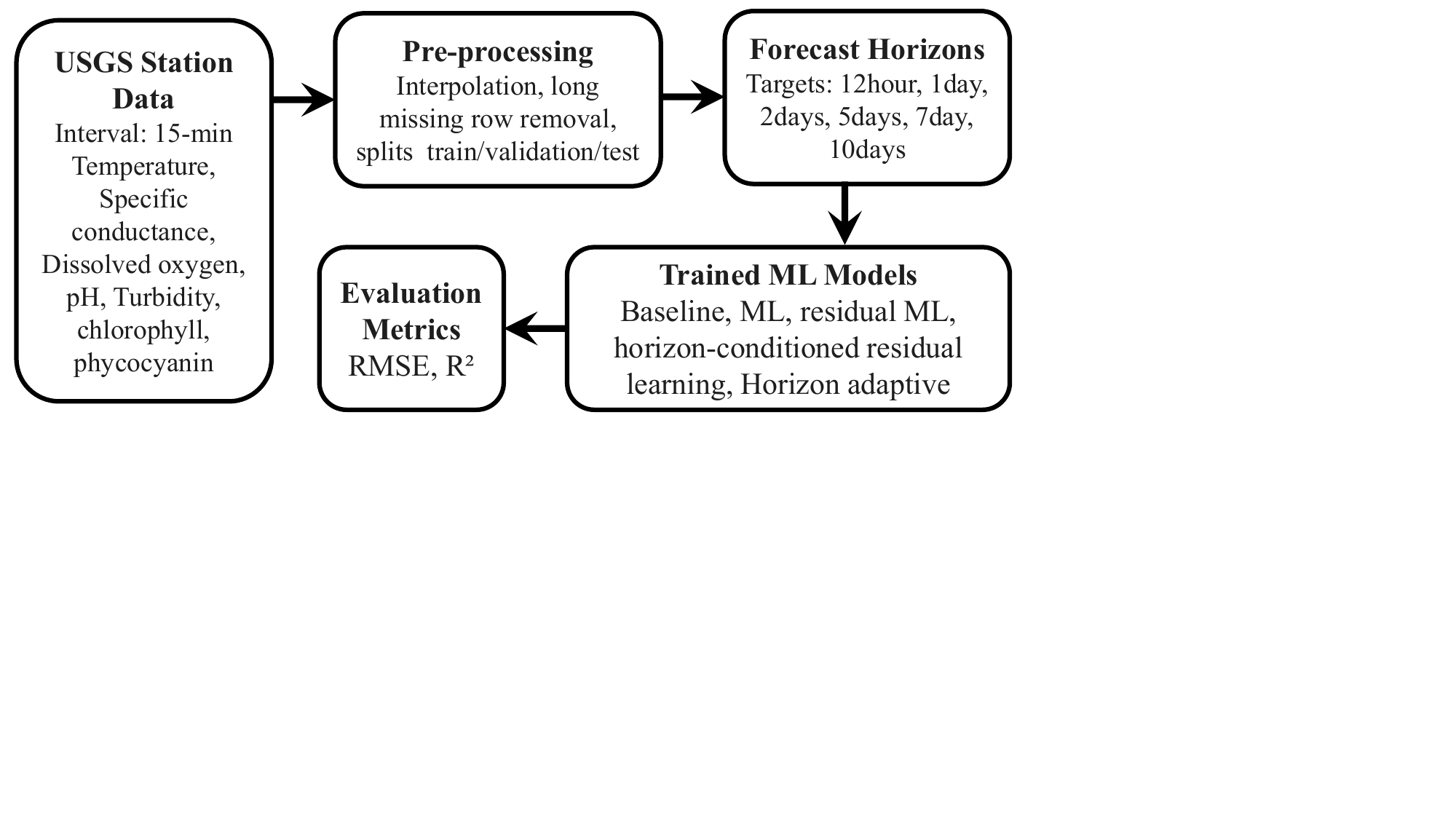}
    \caption{Workflow of the phycocyanin forecasting framework\protect\footnotemark.}
    \label{fig:workflow_diagram}
\end{figure}
\footnotetext{Detailed implementation is available in the GitHub repository \href{https://github.com/Md-Abu-Taher-786/phycocyanin-harp-forecasting}{github.com/Md-Abu-Taher-786/phycocyanin-harp-forecasting.git}.}

\subsection{Model Training and Testing}

For each station and forecast horizon, the dataset was partitioned chronologically into training, validation, and testing subsets to prevent data leakage from future information. 
The regularized records were partitioned chronologically into training (70\%), validation (15\%), and testing (15\%) subsets. For Station A, the validation and testing periods began on April 17, 2025, at 07:30 and October 26, 2025, at 22:00, respectively. For Station B, these periods began on February 3, 2025, at 00:45 and July 19, 2025, at 00:15, respectively. These partition boundaries were established before horizon-specific target construction. Forecast origins and target observations were restricted to the same partition.
Identical input variables and the same target variable were employed across all models to facilitate a consistent and equitable comparison.

The forecasting task was formulated as a supervised multi-horizon time-series forecasting problem, where each method was used to fit a model relating observed water-quality conditions to future phycocyanin concentration at lead times of 12 hours, 1 day, 2 days, 5 days, 7 days, and 10 days.

The experiments were conducted in Google Colaboratory utilizing a Python 3 environment equipped with an NVIDIA L4 GPU accelerator and the most recent runtime version available. This setup was used to facilitate iterative model training and multi-horizon forecasting experiments.

\subsection{Evaluation Metrics}

Model performance was examined using RMSE and $R^2$, for which complete results are reported at every station and horizon. Lower RMSE indicates smaller forecast errors, while higher $R^2$ indicates stronger agreement with observations. RMSE measures prediction-error magnitude and gives greater weight to larger deviations because of the squared-error term~\cite{willmott2005mae}. $R^2$ measures predictive performance relative to the observed test-set mean. Values closer to 1 indicate better performance; a negative value indicates that the forecast is less accurate than predicting the test-set mean. At each horizon, the percentage improvement in RMSE of the best residual or proposed method compared to the best direct method is also evaluated. Fig.~\ref{fig:workflow_diagram} depicts the detailed research workflow, encompassing USGS water-quality data acquisition and preprocessing, subsequent multi-horizon forecast design, and model training. We evaluated model performance using RMSE and $R^2$, with station- and horizon-specific comparisons to identify the most effective forecasting architecture.




Regression metrics, including RMSE and $R^2$, quantify continuous forecast accuracy at specified prediction horizons and are widely used in multi-horizon water-quality forecasting. However, as shown by Fournier \emph{et al.}~\cite{fournier2024lstm}, evaluating operational warning performance also requires metrics for threshold-event detection and temporal accuracy, since strong regression performance alone does not establish the reliability of bloom-onset warnings. Forecast skill was also evaluated against persistence and seasonal climatology:
\begin{equation}
S_{\mathrm{ref}}(h)=100\left(
1-\frac{\mathrm{RMSE}_{m,h}}
{\mathrm{RMSE}_{\mathrm{ref},h}}
\right).
\end{equation}
Positive skill indicates that the forecast has a lower RMSE than the specified reference forecast. Unlike $R^2$, which quantifies improvement relative to the test-set mean, this metric explicitly evaluates performance against a persistence forecast or seasonal climatology.







\section{Forecasting Methods}

\subsection{Reference forecasts}

Persistence is a simple reference forecasting method that assumes the future value of a variable remains equal to its most recently observed value. For phycocyanin forecasting, the persistence forecast can be expressed as $\hat{y}_{t+h}=y_t$, where $\hat{y}_{t+h}$ is the predicted phycocyanin concentration at forecast horizon $h$ and $y_t$ is the current observed concentration. This baseline is demanding for high-frequency water-quality data because variables such as phycocyanin exhibit strong short-term autocorrelation. Therefore, a fitted model should outperform persistence to demonstrate added forecasting skill beyond the current-state continuation assumption \cite{hyndman2021forecasting}.

Seasonal climatology is a distinct baseline forecasting approach that predicts future values using the historical typical value for a corresponding seasonal or temporal period. In this study, seasonal climatology returns the median phycocyanin concentration observed in the training data for similar seasonal and diurnal conditions, such as day-of-year and hour-of-day. This baseline tests whether the proposed methods add skill beyond recurring seasonal patterns. Climatological reference forecasts are commonly used in environmental and hydrological forecasting to assess whether a model adds skill beyond historical average behavior \cite{wilks2011statistical,hyndman2021forecasting}.

\subsection{Direct tree-ensemble methods}

Random Forest (RF) is an ensemble learning algorithm that constructs multiple decision trees using bootstrap samples and random feature selection. The final prediction is obtained by averaging the outputs of individual trees, which helps reduce variance and improve robustness against overfitting. RF is extensively applied for nonlinear regression problems because it can capture complex feature interactions without requiring strong assumptions about data distribution \cite{breiman2001random}.

XGBoost is a gradient-boosting algorithm that builds decision trees sequentially, where each new tree attempts to correct the residual errors of the previous trees. It embeds regularization, shrinkage, and tree-pruning strategies to optimize generalization and reduce overfitting. Because of its strong predictive performance and ability to model nonlinear relationships, XGBoost has been widely applied in structured-data forecasting tasks \cite{chen2016xgboost}.

LightGBM is a gradient-boosting framework that improves computational efficiency through histogram-based learning and leaf-wise tree growth. Compared with traditional level-wise tree construction, the leaf-wise strategy can achieve lower loss with fewer trees, making LightGBM suitable for large-scale and high-frequency sensor datasets. Its efficiency and accuracy make it useful for multivariate water-quality forecasting applications \cite{ke2017lightgbm}.

\subsection{Residual tree-ensemble methods}

Residual RF, Residual XGBoost, and Residual LightGBM were introduced by reformulating the forecasting task as residual prediction rather than direct future-value prediction. Instead of estimating the future phycocyanin concentration directly, the residual models predict the difference between the future phycocyanin value and the current observed value. The residual target can be expressed as
\begin{equation}
r_{t+h}=y_{t+h}-y_t,
\label{eq:residual_target}
\end{equation}
where $y_t$ is the current phycocyanin concentration, $y_{t+h}$ is the observed phycocyanin concentration at forecast horizon $h$, and $r_{t+h}$ is the horizon-specific residual. The final forecast is then obtained as
\begin{equation}
\hat{y}_{t+h}=y_t+\hat{r}_{t+h}.
\label{eq:residual_forecast}
\end{equation}

This formulation embeds persistence in the forecast: a zero residual prediction returns $y_t$. The base algorithms are identical to their direct counterparts~\cite{breiman2001random,chen2016xgboost,ke2017lightgbm}; only the target changes. A zero predicted residual recovers the persistence forecast; however, the residual formulation does not guarantee performance gains over persistence.

\subsection{Horizon-conditioned residual learning (HCR)}

Horizon-conditioned residual learning uses the target in~\eqref{eq:residual_target} but pools samples from all lead times and supplies $h$ as an additional input. HCR-LightGBM then reconstructs each forecast with~\eqref{eq:residual_forecast}. This shares residual structure across horizons rather than fitting each horizon in isolation~\cite{taieb2012review}.

\subsection{Horizon-Adaptive Residual-Persistence (HARP) Ensemble}

HCR-LightGBM serves as both as a standalone forecasting model and as a component of HARP-Ensemble. HARP combines HCR predictions with persistence and seasonal climatology through nonnegative ridge-regression coefficients fitted on validation data and an unconstrained intercept. Although persistence provides a forecast based on the current state, the coefficients are not constrained to sum to one. Consequently, the formulation does not guarantee fallback to persistence or performance superior to persistence.
Let $\hat{y}^{P}_{t+h}$ denote the persistence forecast, $\hat{y}^{C}_{t+h}$ the seasonal climatology forecast, and $\hat{y}^{HCR}_{t+h}$ denote the forecast obtained from the horizon-conditioned residual model. The HARP-Ensemble forecast is expressed as
\begin{equation}
\hat{y}^{\mathrm{HARP}}_{t+h}=w_P\hat{y}^{P}_{t+h}+w_C\hat{y}^{C}_{t+h}+w_H\hat{y}^{\mathrm{HCR}}_{t+h}+b
\label{eq:harp_forecast}
\end{equation}
where $w_P$, $w_C$, and $w_H$ weight persistence, seasonal climatology, and HCR-LightGBM, and $b$ is an intercept. The weights in~\eqref{eq:harp_forecast} are estimated separately for each horizon, which makes the ensemble horizon-adaptive.
The weights were estimated using positive ridge regression on the validation split. For each horizon, the optimization was
\begin{equation}
\min_{\boldsymbol{w},b}
\sum_{i=1}^{n_v}\left(y_i-\boldsymbol{w}^{\mathsf T}\boldsymbol{f}_i-b\right)^2
+\alpha\lVert\boldsymbol{w}\rVert_2^2,
\label{eq:harp_objective}
\end{equation}
\begin{equation}
\text{subject to }\boldsymbol{w}\geq\boldsymbol{0},
\label{eq:harp_constraint}
\end{equation}
where $\boldsymbol{f}_i=[\hat y_i^P,\hat y_i^C,\hat y_i^{\mathrm{HCR}}]^{\mathsf T}$, $\boldsymbol{w}=[w_P,w_C,w_H]^{\mathsf T}$, and $\alpha=1.0$. The intercept is not penalized. The fitted parameters were then fixed for the independent test set.
Thus, the ridge objective in~\eqref{eq:harp_objective} is fitted under the non-negativity constraint in~\eqref{eq:harp_constraint}.

\section{Results}
\subsection{Station A}

Figure~\ref{fig:performance_summary}(a)--(c) summarizes the Station A RMSE, $R^2$, and relative RMSE improvement profiles. At the 12-hour horizon, the best direct tree-ensemble model produced an RMSE of 0.088882 RFU, while the best residual or proposed model reduced RMSE to 0.068078 RFU. At the 1-day horizon, RMSE decreased from 0.098079 RFU to 0.074561 RFU. Similarly, RMSE decreased from 0.154432 RFU to 0.120670 RFU at 2 days, from 0.263020 RFU to 0.210241 RFU at 5 days, from 0.284604 RFU to 0.236012 RFU at 7 days, and from 0.284461 RFU to 0.253027 RFU at 10 days.

The corresponding $R^2$ values increased from 0.882852 to 0.931274 at 12 hours, from 0.857489 to 0.917640 at 1 day, and from 0.647306 to 0.784660 at 2 days. For longer horizons, $R^2$ improved from -0.018351 to 0.349338 at 5 days, from -0.189488 to 0.182012 at 7 days, and from -0.185370 to 0.062135 at 10 days. The negative values at 5, 7, and 10 days are the central empirical finding of this study: at those lead times the direct models explain less variance than the sample mean, whereas the residual formulation restores positive skill.

The RMSE improvement was 23.41\% at 12 hours, 23.98\% at 1 day, 21.86\% at 2 days, 20.07\% at 5 days, 17.07\% at 7 days, and 11.05\% at 10 days. The average RMSE improvement across all six horizons was 19.57\%. The best-performing model was the Residual Random Forest at 12 hours and the HARP-Ensemble from 1 to 10 days.

\subsection{Station B}

\begin{figure*}[!t]
    \centering
    \includegraphics[width=0.75\textwidth]{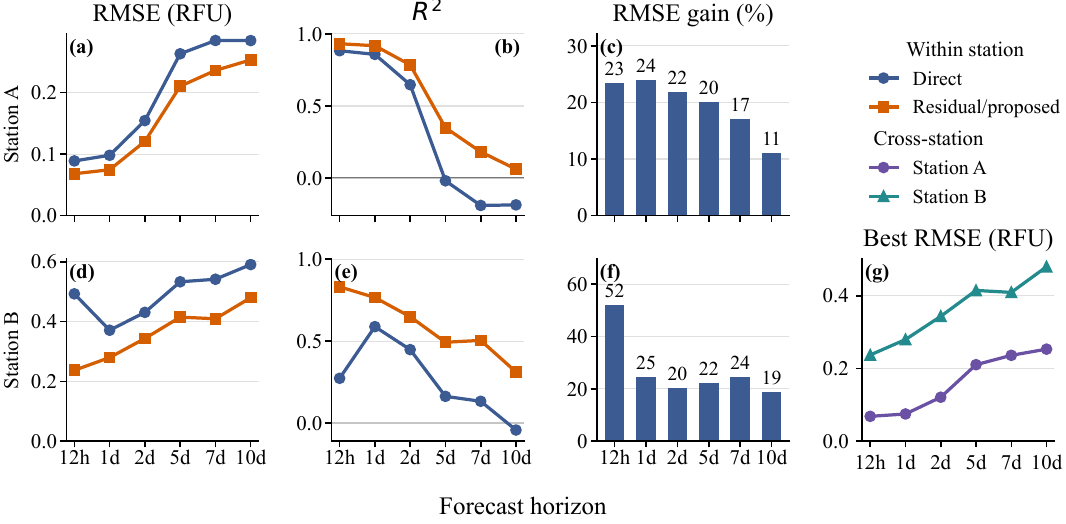}
    \caption{Compact cross-horizon performance summary. Panels (a)--(c) show Station A and panels (d)--(f) show Station B; the columns compare RMSE, $R^2$, and percentage RMSE improvement, respectively. Panel (g) compares the RMSE of the best residual or proposed method at each horizon. Error generally increases with lead time and is consistently higher at Station B; Station B has a small decrease from 5 to 7 days.}
    \label{fig:performance_summary}
\end{figure*}

Figure~\ref{fig:performance_summary}(d)--(f) gives the corresponding Station B profiles. At the 12-hour horizon, the best direct tree-ensemble model produced an RMSE of 0.492628 RFU, while the best residual or proposed model reduced RMSE to 0.236938 RFU. At the 1-day horizon, RMSE decreased from 0.370903 RFU to 0.279463 RFU. Similarly, RMSE decreased from 0.430610 RFU to 0.343378 RFU at 2 days, from 0.532967 RFU to 0.414695 RFU at 5 days, from 0.541442 RFU to 0.409242 RFU at 7 days, and from 0.590613 RFU to 0.479847 RFU at 10 days.

The corresponding $R^2$ values increased from 0.273335 to 0.831901 at 12 hours, from 0.588576 to 0.766430 at 1 day, and from 0.448367 to 0.649226 at 2 days. For longer horizons, $R^2$ improved from 0.163001 to 0.493264 at 5 days, from 0.132972 to 0.504675 at 7 days, and from -0.042463 to 0.311887 at 10 days.

The RMSE improvement was 51.91\% at 12 hours, 24.65\% at 1 day, 20.26\% at 2 days, 22.19\% at 5 days, 24.42\% at 7 days, and 18.75\% at 10 days. The average RMSE improvement across all six horizons was 27.03\%. The best-performing model was the Residual Random Forest at 12 hours, 1 day, and 7 days; Residual LightGBM at 2 and 10 days; and HCR-LightGBM at 5 days. Table~\ref{tab:results_summary} consolidates the complete direct-versus-residual comparison for both stations.

\begin{table*}[!t]
\centering
\caption{Cross-horizon comparison of reference forecasts
and the best direct and residual/proposed methods
under the original experimental protocol}
\label{tab:results_summary}
\scriptsize
\setlength{\tabcolsep}{3pt}
\renewcommand{\arraystretch}{1.12}

\begin{tabular}{@{}llccccrl@{}}
\toprule
\textbf{Station} &
\textbf{Horizon} &
\shortstack{\textbf{Persistence}\\RMSE / $R^2$} &
\shortstack{\textbf{Climatology}\\RMSE / $R^2$} &
\shortstack{\textbf{Best Direct}\\RMSE / $R^2$} &
\shortstack{\textbf{Best Residual}\\RMSE / $R^2$} &
\textbf{Gain over Direct(\%)} &
\textbf{Best Residual/Proposed Method} \\
\midrule

A & 12 h &
0.0768 / 0.9126 &
0.3394 / -0.7085 &
0.0889 / 0.8829 &
0.0681 / 0.9313 &
23.41 & Residual Random Forest \\

A & 1 d &
0.0765 / 0.9133 &
0.3398 / -0.7106 &
0.0981 / 0.8575 &
0.0746 / 0.9176 &
23.98 & HARP-Ensemble \\

A & 2 d &
0.1270 / 0.7614 &
0.3405 / -0.7149 &
0.1544 / 0.6473 &
0.1207 / 0.7847 &
21.86 & HARP-Ensemble \\

A & 5 d &
0.2365 / 0.1768 &
0.3425 / -0.7264 &
0.2630 / -0.0184 &
0.2102 / 0.3493 &
20.07 & HARP-Ensemble \\

A & 7 d &
0.2750 / -0.1102 &
0.3435 / -0.7331 &
0.2846 / -0.1895 &
0.2360 / 0.1820 &
17.07 & HARP-Ensemble \\

A & 10 d &
0.2986 / -0.3057 &
0.3457 / -0.7508 &
0.2845 / -0.1854 &
0.2530 / 0.0621 &
11.05 & HARP-Ensemble \\

\addlinespace
\midrule

B & 12 h &
0.2533 / 0.8079 &
1.2056 / -3.3518 &
0.4926 / 0.2733 &
0.2369 / 0.8319 &
51.91 & Residual Random Forest \\

B & 1 d &
0.2821 / 0.7620 &
1.2071 / -3.3580 &
0.3709 / 0.5886 &
0.2795 / 0.7664 &
24.65 & Residual Random Forest \\

B & 2 d &
0.3650 / 0.6036 &
1.2107 / -3.3604 &
0.4306 / 0.4484 &
0.3434 / 0.6492 &
20.26 & Residual LightGBM \\

B & 5 d &
0.5139 / 0.2217 &
1.2210 / -3.3933 &
0.5330 / 0.1630 &
0.4147 / 0.4933 &
22.19 & HCR-LightGBM \\

B & 7 d &
0.5841 / -0.0089 &
1.2266 / -3.4499 &
0.5414 / 0.1330 &
0.4092 / 0.5047 &
24.42 & Residual Random Forest \\

B & 10 d &
0.6761 / -0.3660 &
1.2009 / -3.3099 &
0.5906 / -0.0425 &
0.4798 / 0.3119 &
18.75 & Residual LightGBM \\

\bottomrule
\end{tabular}

\vspace{2pt}
\parbox{\textwidth}{\scriptsize

}
\end{table*}

\section{Discussion and Future Work}
\subsection{Discussion}

Empirical results demonstrate that residual-learning formulations outperform direct tree-ensemble models across multi-horizon phycocyanin forecasting tasks. The residual and proposed methods achieved average RMSE reductions of 19.57\% for Station A, with horizon-specific reductions ranging from 11.05\% to 23.98\%, and 27.03\% for Station B, with reductions ranging from 18.75\% to 51.91\%. The proposed residual-based methods improve on persistence by learning and correcting its prediction errors. At a 12-hour forecast horizon, the residual approach reduces persistence RMSE by 11.33\% at Station A and 6.47\% at Station B. These improvements become particularly significant at longer horizons, reaching 15.27\% and 29.03\%, respectively, at 10 days.

The horizon profiles differ between stations. At Station A, the improvement is largest at 1 day (23.98\%) and then narrows steadily to 11.05\% at 10 days. The residual formulation therefore remains beneficial throughout the tested range, but its margin over the best direct model decreases as persistence loses relevance. At Station B, the largest improvement occurs at 12 hours (51.91\%), followed by a variable 18.75\%--24.65\% gain over longer horizons. This non-monotonic pattern supports evaluating each horizon directly instead of extrapolating short-horizon behavior.


The $R^2$ values indicate that at Station A, the best direct models fall below zero after five days, underperforming compared to the test-set mean. In contrast, residual and proposed methods maintain positive $R^2$ at these horizons. Residual parameterization offers a reliable fallback, as a zero residual prediction indicates persistence rather than the series mean.

The optimal forecasting method depends on both station and forecast horizon. For Station A, the 12-hour horizon favored Residual Random Forest, while the 1-day to 10-day horizons favored HARP-Ensemble. This suggests that short-term forecasting benefits from a horizon-specific residual correction, whereas longer horizons can benefit from combining current-state, seasonal, and cross-horizon information. Station B showed greater method heterogeneity: Residual Random Forest was best at 12 hours, 1 day, and 7 days; Residual LightGBM at 2 and 10 days; and HCR-LightGBM at 5 days. HARP-Ensemble was therefore not uniformly superior, and the results do not support selecting one architecture for all sites.

Panel (g) in Fig.~\ref{fig:performance_summary} shows that forecasting error generally increased with lead time, although Station B improved slightly from 5 to 7 days. Station B had higher RMSE than Station A at every horizon. Because RMSE is scale dependent, this difference can reflect a wider or more variable RFU distribution and should not by itself be interpreted as proof that Station B is intrinsically harder to forecast. The within-station percentage improvements and $R^2$ values provide the more defensible comparisons.


The evaluation currently covers only two stations in southeastern Texas, highlighting the need to analyze additional locations to confirm station dependence and to identify underlying physical causes. Ensemble weights are fitted on a single chronological validation split, indicating that future work should examine their robustness across varying distribution shifts. As comparisons are based on point estimates without confidence intervals or block-bootstrap uncertainty, subsequent studies should incorporate statistical significance testing to distinguish meaningful differences between horizons. Furthermore, RMSE and $R^2$ metrics, which summarize the entire record, can be influenced by quiescent periods; future efforts could include event-specific metrics such as recall, precision, lead-time accuracy, and false-alarm rate during bloom onset. Lastly, the current summary results do not provide separate cross-horizon error values for persistence and seasonal climatology, suggesting that future work should include detailed error decomposition to facilitate a comprehensive ranking of reference forecasts.

Phycocyanin relative fluorescence (RFU) is an indirect optical indicator of cyanobacterial pigment activity, rather than a direct measure of bloom occurrence or cyanotoxin concentration. Accordingly, the proposed forecasts should be interpreted as predictions of future fluorescence conditions, not as confirmed warnings of harmful algal blooms or toxicity. Operational use would require independent validation against bloom observations, measurements of cyanobacterial abundance, or cyanotoxin analyses.


\subsection{Future Work}


Future work should evaluate additional stations, include external drivers such as rainfall, streamflow, water level, solar radiation, and wind, and report separate skill scores against persistence and climatology. Event-based testing should detect bloom-onset episodes and evaluate recall, precision, false-alarm rate, and warning lead time at operational thresholds. Block-bootstrap intervals can quantify uncertainty related to autocorrelation. Periodic retraining and reweighting in online evaluation are necessary to verify ensemble reliability amid seasonal and interannual variability.

\section{Conclusion}

Residual learning improved multi-horizon phycocyanin forecasts at both stations. Relative to the best direct tree ensemble at each horizon, the best residual or proposed method reduced average RMSE by 19.57\% at Station A and 27.03\% at Station B. It also maintained positive $R^2$ at long horizons where the best direct model became negative. HARP-Ensemble was strongest for Station A from 1 to 10 days, whereas Station B favored different residual methods at different horizons. The main conclusion is therefore not that one proposed model dominates everywhere, but that retaining persistence through residual learning is consistently useful and that the final architecture should be selected by station and horizon. Broader station coverage, explicit reference-forecast results, and event-based validation are required before operational deployment.

\section{Acknowledgment}
Generative AI tools were used for language editing only. All data analysis, method design, and results were developed and verified by the authors.

\bibliographystyle{IEEEtran}
\bibliography{references}

\end{document}